%% file: main.tex
\documentclass[10pt]{article} %
\usepackage[preprint]{tmlr}

\input{math_commands.tex}

\usepackage{hyperref}
\usepackage{url}

\usepackage{enumitem}
\usepackage{amsmath}
\usepackage{amssymb}
\usepackage{mathtools}
\usepackage{amsthm}
\usepackage{thmtools}
\usepackage{booktabs}       %
\usepackage{subcaption}

\theoremstyle{plain}

\theoremstyle{definition}

\theoremstyle{remark}

\title{Automating Meta-Learning by Learning to \\ Map Task Distributions to Initial Weights}

\author{\name Yan Weng \email rogerweng2026@gmail.com \\
      \addr Princeton University
      \AND
      \name Thomas L. Griffiths \email tomg@princeton.edu \\
      \addr Princeton University
      \AND
      \name Jake C. Snell \email jsnell@princeton.edu\\
      \addr Princeton University}

\def\month{MM}  %
\def\year{YYYY} %
\def\openreview{\url{https://openreview.net/forum?id=XXXX}} %

\begin{document}

\maketitle

\begin{abstract}
Meta-learning recovers the Bayes-optimal learner for a particular distribution over tasks. However, meta-learning is slow and requires retraining from scratch if we modify that distribution. We present an approach that directly learns a mapping from a task distribution to the Bayes-optimal parameters of the learner (for a neural network, the initial weights of the network). We derive the optimal mapping for linear-Gaussian models and then demonstrate that hypernetworks can learn this mapping from empirical data for both linear and non-linear models.  This approach reduces the computational resources required to make adaptive learners: by leveraging the structure of task distributions, we can meta-learn once and then quickly adapt to new settings with a single forward pass through the learned mapping.
\end{abstract}

\section{Introduction}
Acting adaptively in the world is a crucial prerequisite for strong artificial intelligence. For example, a home chef robot should cook differently for an infant than for an esteemed dinner guest, even though in both cases it should obey common principles such as safe food handling. The process of learning from experience to solve a variety of related tasks is  captured by the idea of \emph{meta-learning} \citep{schmidhuber1987evolutionary,bengio1991learning,naik1992meta,caruana1998multitask,thrun1998learning}. In meta-learning, a \emph{task distribution} encodes which tasks the learning agent is likely to encounter at test-time. At each iteration of meta-learning, a task is sampled from this distribution and the learner adjusts its parameters to solve this task more effectively. Over the course of training, the learner acquires a set of parameters that are optimal for that distribution over tasks.

Although powerful, meta-learning is computationally expensive since it typically requires iterating over many tasks sampled from the target task distribution. It is thus difficult to accommodate changes to the environment, since this would require retraining on a new task distribution. Motivated by this limitation, we ask: \emph{can we meta-learn once and quickly adapt to new task distributions without retraining?}

We present an approach in which we learn a mapping directly from the parameters of the task distribution to the parameters of the learner. We focus on a version of Model-Agnostic Meta-Learning \citep[MAML;][]{finn2017model} applied to neural networks, where the meta-learned parameters are the initial weights of a network. In this setting, learning the mapping from distributions to weights can be done via a kind of \emph{hypernetwork} \citep{ha2017hypernetworks}. After meta-learning, transfer to new environments is trivially achieved by passing the new task parameters through the learned mapping.

Our method achieves efficient transfer to new task distributions with minimal loss in accuracy while taking nearly the same time to train as vanilla meta-learning. We additionally provide a theoretical characterization of the optimal weight initialization in a linear-Gaussian model. We show empirically that our learned hypernetwork is able to accurately predict these weights as a function of task parameters in both linear and non-linear settings. Our contributions are:
\begin{itemize}[nosep]
    \item We identify the Bayes-optimal meta-learner in a linear-Gaussian setting, deriving the optimal weights as a function of the task distribution.  
    \item We introduce an approach that uses a hypernetwork to learn the mapping from task distributions to effective initial weights of a meta-learner.
    \item We show empirically in both linear and nonlinear settings that our approach enables efficient transfer to new task distributions with little loss in accuracy and very little extra computation relative to vanilla meta-learning.
\end{itemize}

\section{Background}\label{sec:background}

\subsection{Gradient-based Meta-learning}

A variety of approaches have been taken to meta-learning, including learning the parameters of optimization algorithms \citep{schmidhuber1987evolutionary,bengio1992optimization}, learning metric spaces in which to apply learning \citep{bottou1992local}, and learning the hyperparameters of hierarchical Bayesian models \citep{baxter1998theoretical,heskes1998solving}. In gradient-based meta-learning, each task is assumed to be performed by a separate learner that is trained to perform that task via gradient-descent. The parameters of the learners are adjusted by optimizing their performance across all the tasks. 

Model-Agnostic Meta-Learning \citep{finn2017model} is an influential gradient-based meta-learning algorithm. In MAML, the parameters of the learners are adjusted by differentiating through the gradient-based learning process. In a common application, we might have a set of learners that are neural networks, each with a set of weights $\bm{\theta}$. Each task $t$ has an associated loss $\ell_t (\bm{\theta})$. To capture the similarity between tasks, we assume that all learners are given initial weights $\bm{\theta}_0$. After applying one step of gradient descent, the weights of the learner performing task $t$ will then be $\bm{\theta}_t = \bm{\theta}_0 - \alpha \nabla \ell_t (\bm{\theta}_0)$, where $\alpha$ is a learning rate. The total loss across all tasks is ${\cal L} = \sum_t \ell_t (\bm{\theta}_t)$. This total loss can be differentiated with respect to $\bm{\theta}_0$, pushing the derivative through the gradient of $\ell_t$, making it possible to apply gradient descent to optimize $\bm{\theta}_0$ across tasks.

\subsection{Meta-learning as Hierarchical Bayes}\label{sec:background_hierarchical_bayes}

As noted above, meta-learning has deep connections to hierarchical Bayesian inference \citep{baxter1998theoretical,heskes1998solving}. In a hierarchical Bayesian model, each task involves inferring some unknown parameters $\bm{\theta}_t$ based on observed data. This is done by Bayesian inference, with a prior distribution with hyperparameters shared across all tasks. The hyperparameters can be adjusted based on the information provided by the data aggregated across all tasks, providing a way to adapt the task-specific Bayesian learners based on the shared statistical structure of those tasks. 

This view of meta-learning can be connected directly to the gradient-based approach outlined above \citep{grant2018recasting}. In hierarchical Bayesian inference, we are interested in maximizing the marginal likelihood for a given task, 
\begin{equation}
p(\bm{y}_t|\bm{\theta}_0) =  \int p({\bm y}|\bm{\theta}_t) p(\bm{\theta}_t| \bm{\theta}_0) \, d\bm{\theta}_t \approx p({\bm y}|\hat{\bm{\theta}}_t) p(\hat{\bm{\theta}}_t| \bm{\theta}_0) 
\end{equation}
where $\hat{\bm{\theta}}_t$ is the MAP value of $\bm{\theta}_t$. Gradient descent with a limited number of iterations is equivalent to finding the maximum a posteriori (MAP) parameter value  with a specific Gaussian prior for linear models, with the mean of that prior corresponding to the initial weights used in gradient descent. Learning those initial weights $\bm{\theta}_0$ can thus be viewed as estimating the hyperparameters of the prior. Viewed from this perspective, MAML is an effective algorithm for approximating hierarchical Bayesian inference.

\subsection{Hypernetworks}

Given the high computational cost of training a neural network via gradient descent, it is attractive to find other ways to estimate the weights that should be used to perform a specific task. Intuitively, there should exist some mapping from tasks to the ideal weights of a neural network. If we could just learn that mapping, we would no longer need to train networks via gradient descent. 

Hypernetworks \citep{ha2017hypernetworks} are a method for solving this problem, using neural networks to learn weights for other neural networks. While originally used to automatically generate blocks of weights for structured architectures such as convolutional neural networks and long short-term memory networks, hypernetworks have been used in a range of settings where the weights of a network need to be generated based on context \citep{chauhan2024brief}.

\section{Learning to Map Task Distributions to Initial Weights}

In meta-learning, task distributions are typically considered in isolation. However, by considering the relationships between task distributions we open the door to learning the corresponding relationships between meta-learners optimized under these task distributions. This way of thinking  leads to new efficient methods for fine-tuning and adaptation. In Section~\ref{sec:ours_formulation}, we describe our meta-learning formulation, which is grounded in the principles of probabilistic inference. In Section~\ref{sec:ours_blr}, we consider a meta-learned Bayesian linear regression model and derive the optimal model hyperparameters in closed form.
Motivated by these insights, in Section~\ref{sec:ours_approach} we present our practical approach for learning the mapping from task distributions to initial model weights.

\subsection{Meta-learning Formulation}\label{sec:ours_formulation}
We begin by introducing a common formulation of the meta-learning problem. Our goal is to specify a framework that is sufficiently abstract to capture a wide range of problems, yet detailed enough to contextualize our novel hypernetwork-based approach.

\noindent {\bf Task Distribution.} In meta-learning, the task distribution specifies the relative importance of tasks within the environment. We assume that each task is represented by a vector $\rvw$. The task distribution therefore corresponds to some distribution $p(\rvw ; \bm{\eta})$ over task vectors parameterized by $\bm{\eta}$. A task vector $\rvw$ can be used to parameterize a joint distribution over data $(\rvx, \rvy)$: $\rvx, \rvy \sim p(\rvx, \rvy ; \rvw)$. For example, $\rvw$ might be the coefficients of the ground truth regressor or may define key properties of an environment.

\noindent{\bf Meta-learning Objective.} The per-task adapted parameters of the meta-learned model are denoted by $\bm{\theta}$. The model then learns parameters $\bm{\xi}$ such that the distribution over task-specific parameters $p(\bm{\theta} \mid \bm{\xi})$ that yields high marginal likelihood for data sampled from the task distribution. The functional form of the learned prior distribution $p(\bm{\theta} \mid \bm{\xi})$ depends on the method. For MAML, $\bm{\xi}$ is simply a weight initialization $\bm{\theta}_0$ and the distribution over weights is defined implicitly centered at $\bm{\theta} = \bm{\theta}_0$.

The objective of meta-learning is to minimize the negative log marginal likelihood using data sampled from the task distribution:
\begin{equation}
    \mathcal{L}(\bm{\xi}; \rvx, \rvy) \triangleq p(\rvx, \rvy \mid \bm{\xi} ) =   \int p(\rvx, \rvy \mid \bm{\theta}) p(\bm{\theta} \mid \bm{\xi}) \, d\bm{\theta} \qquad  J(\bm{\xi} ; \rvx, \rvy) \triangleq -\log \mathcal{L}(\bm{\xi}; \rvx, \rvy).
\end{equation}
These objectives are often treated in their discriminative form, i.e. modeling the distribution of $\rvy$ conditioned on $\rvx$ rather than the more general forms shown here. For the sake of simplicity, we model only the conditional distribution $p(\rvy \mid \rvx)$ for the rest of this paper. We therefore omit the explicit dependence of $\mathcal{L}$ and $J$ on $\rvx$ when it is clear from context. As discussed in Section~\ref{sec:background}, for MAML this objective is often approximated by minimizing the test loss on held-out (query) examples after adapting on a small set of training (support) examples.

\subsection{Optimal Meta-learning in a Tractable Setting: Bayesian Linear Regression}\label{sec:ours_blr}

In this section, we consider a worked example where the learner is a Bayesian linear regression model. Both the task vectors and model parameters are generated from a Gaussian distribution. Each task vector $\rvw$ represents a target function which is potentially nonlinear. The model predictions are taken to be linear. These assumptions allow us to derive the optimal model hyperparameters $\bm{\xi}$ as a function of the task hyperparameters $\bm{\eta}$ that define the distribution $p(\rvw ; \bm{\eta})$. This relationship between the task hyperparameters and optimal model hyperparameters is crucial in motivating our method, which will be introduced in Section~\ref{sec:ours_approach}.
 
\noindent{\bf Task Distribution.} The task distribution is specified as:
\begin{equation}
    \rvw \sim \mathcal{N}(\bm{\mu}_\rvw, \bm{\Sigma}_\rvw) \qquad \rvx_i \sim \mathcal{N}(\bm{\mu}_\rvx, \sigma_\rvx^2 \rmI)\text{ for }i=1,2,\ldots,n,  \qquad \rvy \sim \mathcal{N}(\bm{\Phi}_\rvx\rvw, \sigma^2 \rmI),\label{eq:linear_gaussian_task_distribution}
\end{equation}
where $\bm{\eta} \triangleq \{ \bm{\mu}_\rvw, \bm{\Sigma}_\rvw \}$ are the task hyperparameters, $\rvx_i$ is an input example, and $\bm{\Phi}_\rvx \in \mathbb{R}^{n \times p}$ is a feature matrix where each row is obtained by applying an arbitrary (possibly nonlinear) feature function $\phi$ to to the corresponding input $\rvx_i$. We drop the explicit dependence on $\rvx$ and simply write $\bm{\Phi}$ when $\rvx$ is clear from context. Note that the target regression function for a task may be expressed explicitly as $f_\rvw(\rvx) = \langle \phi(\rvx), \rvw \rangle$

\noindent{\bf Meta-learned Model.} We assume the model is standard Bayesian linear regression. The predictive distribution over a vector of regression targets $\rvy \in \mathbb{R}^n$ is a Gaussian with the predictive mean being a linear function of the inputs: $p(\rvy \mid \bm{\theta}) = \mathcal{N}(\rvy \mid \rmX \bm{\theta}, \sigma_0^2 \rmI),$ where $\rmX \in \mathbb{R}^{n \times d}$ is the design matrix obtained by taking each row to be an input example $\rvx_i$. Let the model hyperparameters $\bm{\xi} \triangleq \{ \rvm_0, \rmP_0 \}$ consist of a prior mean $\rvm_0 \in \mathbb{R}$ and a prior covariance $\rmP_0 \in \mathbb{R}^{d \times d}$. Note that the structure of the meta-learned model mirrors that of the task distribution, but the task distribution depends on the feature function $\phi$ whereas the model does not. Similar to the predictive distribution, the model distribution over $\bm{\theta}$ is also assumed to be Gaussian:
\begin{equation}
p(\bm{\theta} \mid \bm{\xi}) = \mathcal{N}(\bm{\theta} \mid \rvm_0, \rmP_0).\label{eq:linear_gaussian_model_distribution}
\end{equation}
This conjugacy between the predictive distribution the and prior allows the marginal likelihood objective to be computed in closed-form, as we shall soon see.

\noindent{\bf Marginal Likelihood.} The marginal likelihood given observed task data is obtained by marginalizing over the model parameters $\bm{\theta}$:
\begin{equation}
    \mathcal{L}(\rvm_0, \rmP_0; \rvy) = \int \mathcal{N}(\rvy \mid \rmX \bm{\theta}, \sigma_0^2 \rmI)  \mathcal{N}(\bm{\theta} \mid \rvm_0, \rmP_0) \, d\bm{\theta} = \mathcal{N}(\rvy \mid \rmX \rvm_0, \rmX \rmP_0 \rmX^\top + \sigma_0^2 \rmI).
\end{equation}
We can further marginalize over $\rvy$~(\Eqref{eq:linear_gaussian_task_distribution}) to compute the expected marginal likelihood given the task vector $\rvw$:
\begin{equation}
    \mathcal{L}(\rvm_0, \rmP_0; \rvw) = \int \mathcal{N}(\rvy \mid \bm{\Phi} \rvw, \sigma^2 \rmI) \mathcal{L}(\rvm_0, \rmP_0; \rvy) \, d \rvy = \mathcal{N}(\rmX \rvm_0 \mid \bm{\Phi} \rvw, \rmX \rmP_0 \rmX^\top + (\sigma_0^2 + \sigma^2) \rmI).
\end{equation}
Moreover, using the fact that $\rvw \sim \mathcal{N}(\bm{\mu}_\rvw, \bm{\Sigma}_\rvw)$, the task vectors can be marginalized over as well:
\begin{equation}
    \mathcal{L}(\rvm_0, \rmP_0) = \int p(\rvw \mid \bm{\mu}_\rvw, \bm{\Sigma}_\rvw) \mathcal{L}(\rvm_0, \rmP_0; \rvw) \, d\rvw = \mathcal{N}(\rmX \rvm_0 \mid \bm{\Phi} \bm{\mu}_\rvw, \tilde{\bm{\Sigma}}), 
\end{equation}
where $\tilde{\bm{\Sigma}} = \rmX \rmP_0 \rmX^\top + \bm{\Phi} \bm{\Sigma}_\rvw \bm{\Phi}^\top + (\sigma_0^2 + \sigma^2) \rmI$. Now we are ready to solve for the model hyperparameters $\bm{\xi}^*$ that minimize the negative log marginal likelihood $J(\rvm_0, \rmP_0) = -\log \mathcal{L}(\rvm_0, \rmP_0 \rmX)$.

\begin{restatable}[Optimal model hyperparameters for meta-learned Bayesian linear regression]{theorem}{optimalblr}\label{thm:optimalblr}
Let the task distribution and model distribution be defined as in Equations~\ref{eq:linear_gaussian_task_distribution} and \ref{eq:linear_gaussian_model_distribution}, respectively. Then the model hyperparameters that minimize the negative log marginal likelihood $J(\rvm_0, \rmP_0)$ are given by:
\begin{equation}
    \rvm_0^* = \tilde{\rmX}^\top \bm{\Phi} \bm{\mu}_\rvw  \qquad
    \rmP_0^* = \tilde{\rmX}^\top \left[\rvr \rvr^\top - \left( \bm{\Phi} \bm{\Sigma}_\rvw \bm{\Phi}^\top + (\sigma_0^2 + \sigma^2) \rmI \right) \right] \tilde{\rmX}, \label{eq:blr_optimal_mean}
\end{equation}
where $\rvr = (\rmX \rvm^*_0 - \bm{\Phi} \bm{\mu}_\rvw)$ and $\tilde{\rmX} =  \rmX (\rmX^\top \rmX)^{-1}$.
\vspace{-10pt}
\end{restatable}
\begin{proof}
  Proofs for all theoretical results are in Appendix~\ref{sec:appendix_proofs}.
\vspace{-10pt}
\end{proof}
In Appendix~\ref{sec:exp_verification}, we confirm the validity of our theoretical result for the optimal model hyperparameters in the meta-learned Bayesian linear regression setting. Importantly,  Theorem~\ref{thm:optimalblr} shows how the optimal hyperparameters $\bm{\xi}^* = \{\rvm_0^*, \rmP_0^* \}$ can be expressed in terms of the task distribution parameters $\bm{\eta} = \{ \bm{\mu}_\rvw, \bm{\Sigma}_\rvw \}$. Therefore, different \emph{task distributions} require different \emph{model hyperparameters} (e.g. weight initializations). Crucially, learning the relationship between these two will enable fast adaptation to new task environments. This is the observation we seek to exploit in our hypernetwork-based approach.

\subsection{Approximately Optimal Meta-learning via Hypernetworks}\label{sec:ours_approach}

In more general meta-learning problems, we may not be able to derive a closed-form expression for the optimal hyperparameters, as we did in Theorem~\ref{thm:optimalblr}. Therefore, in this section we discuss our proposed approach to \emph{learn} the mapping $\bm{\eta} \rightarrow \bm{\xi}$ from the task distribution parameters to model hyperparameters. We assume that the underlying model is a deep neural network. The model generates a predictive distribution over targets by passing the input data through a deep neural network with parameters $\bm{\theta}$. This setup captures modeling in many prominent domains, including classification, regression, autoregressive language modeling, and reinforcement learning. 

A na\"ive approach to modeling $p(\bm{\theta} \mid \bm{\xi})$ would be computationally costly due to the need to perform probabilistic inference over the weights of a neural network. To derive a more practically feasible algorithm, we let the model hyperparameters be simply the initialization $\bm{\theta}_0$ of the neural network weights. These weights are adapted to each task by  a few steps of gradient descent,  as in MAML.

Since the output of the learned mapping $\bm{\eta} \rightarrow \bm{\xi}$ is therefore a set of neural network weights $\bm{\theta}_0$, we propose to let the mapping be represented by a hypernetwork with parameters $\bm{\phi}$ and use a meta-learning objective analogous to MAML:
\begin{equation}
    \bm{\theta}_0 = h_{\bm{\phi}}(\bm{\eta}), \qquad
    \hat{\bm{\theta}} = \bm{\theta}_0 - \alpha \nabla_{\bm{\theta}} J,  \qquad
    \mathcal{L}(\bm{\phi}) = J(\hat{\bm{\theta}}),\label{eq:hyper_objective}
\end{equation}
where $J(\cdot)$ is the task-specific loss and $\mathcal{L}(\bm{\phi})$ is the outer-loop (meta) loss. Over the course of meta-learning, the hypernetwork learns how to predict good parameter initializations for solving tasks sampled from the task distribution. Note that here, unlike the previous section, we do not assume knowledge of the task distribution's functional form. We only need to be able to sample task data in order to be able to minimize $\mathcal{L}(\bm{\phi})$ in ~\Eqref{eq:hyper_objective}.

The key benefit of our approach is the ability to seamlessly adapt to new task distributions. Since each task distribution is represented by parameters $\bm{\eta}$, we can easily adapt to a new task distribution (corresponding to a new task environment) with parameters $\tilde{\bm{\eta}}$ by a single forward pass through the hypernetwork to get a new predicted weight initialization $\tilde{\bm{\theta}}_0 = h_{\bm{\phi}}(\tilde{\bm{\eta}})$. This highlights the benefits of meta-learning once with a diverse set of task distributions: we no longer need to undergo the expensive meta-learning process again upon change of the environment.

\section{Experiments}\label{sec:experiments}

In this section we examine the experimental performance of our proposed method across several settings: linear regression (Section~\ref{sec:exp_linear_gaussian}), nonlinear regression with MLPs (Section~\ref{sec:exp_mlp}), image classification on rotated MNIST (Section~\ref{sec:exp_rotmnist}), and few-shot classification on mini-Imagenet with varying levels of input corruption (Section~\ref{sec:exp_miniimagenet_2d}).
Full experimental details may be found in Appendix~\ref{sec:appendix_experimental_details}.

\textbf{Baselines.} Across each of our experiments, we compare our meta-learned hypernetworks to two main types of baselines.  The first baseline, \emph{Oracle MAML}, has oracle access to test-time priors and meta-learns a separate setting of $\bm{\theta}_0$ for each prior by sampling task vectors directly. This baseline represents an upper bound on how well we can reasonably expect our hypernetwork-based method to perform. However, this level of performance is typically unachievable in practice because we rarely have privileged access to test-time task distributions beforehand. Moreover, this strategy is computationally expensive because the computation scales linearly with the number of priors evaluated. The second baseline, \emph{Pooled MAML}, is equivalent to our method but has no hypernetwork. Instead, it uses a single learned initialization of $\bm{\theta}_0$ and a single step-size parameter that is shared across all priors. Comparing to this baseline allows us to directly measure the increase in performance due to using the hypernetwork. Analysis of computational cost for each of the baselines is in Appendix~\ref{sec:appendix_computational_cost}.

\subsection{Linear-Gaussian experiments}~\label{sec:exp_linear_gaussian}
We now empirically validate our proposed hypernetwork approach in a linear-Gaussian setting. As in previous sections, we consider a regression task where each task vector represents a target function $f_\rvw(\rvx) = \rvx^\top \rvw$. Input points  $\rvx_i \in \mathbb{R}^2$ are drawn i.i.d. from a standard Gaussian $\rvx_i \sim \mathcal{N}(\bm{0}, \rmI)$ and the targets are sampled as $y_i \sim \mathcal{N}(f_\rvw(\rvx_i), \sigma_y^2)$. Task vectors are sampled as $\rvw_i \sim \mathcal{N}(\bm{\mu}_\rvw, \sigma_\rvw^2 \rmI)$, where $\bm{\mu}_\rvw \in \mathbb{R}^2$. Each task consists of a \emph{support set} of labeled data for task-specific adaptation and a \emph{query set} on which predictive performance is computed.

In order to meta-learn with a diversity of task distributions,  $\bm{\mu}_\rvw$ is sampled uniformly at random from $[-3, 3]^2$ over the course of meta-learning. Given $\bm{\mu}_\rvw$, we sample many tasks $\rvw_i$ and for each task perform one-step adaptation on the support set, initialized at $\bm{\theta}_0$. After adaptation, loss is computed on the query set. Then the hypernetwork parameters are updated by backpropagation in order to minimize this query loss by taking a gradient descent step with respect to the hypernetwork parameters $\phi$. This procedure enables generalization to new task distributions without re-training. For the sake of computational efficiency, we use first-order MAML for all experiments.

\noindent{\bf Results.} For all methods, we evaluate performance after one inner gradient update on each task’s support set, and report the coefficient of determination ($R^2$) and normalized mean squared error (nMSE) on a held-out test prior using a larger evaluation set. Results are shown in Table \ref{tab:gaussian_results}. Our meta-learned hypernetwork achieves the same performance as Oracle MAML, recovering the optimal solution, and significantly outperforms Pooled MAML.

\begin{table}[t]
\caption{Comparison of meta-learning approaches on Gaussian linear regression. Higher $R^2$ and lower nMSE are better. Pooled MAML shares an initialization $\bm{\theta}_0$ across all task distributions while Oracle MAML is able to retrain a separate $\bm{\theta}_0$ for each.}%
\begin{center}
\begin{tabular}{lcc}
\toprule
{\bf Method} & \textbf{R}$^2$ $(\uparrow)$ & \textbf{nMSE} $(\downarrow)$ \\
\midrule
Oracle MAML & 0.8111 & 0.7062 \\
\midrule
Pooled MAML & 0.1259 & 0.8557 \\
Meta-learned Hypernet (Ours)  & \textbf{0.8111} & \textbf{0.7045} \\
\bottomrule
\end{tabular}
\end{center}
\label{tab:gaussian_results}
\vspace{-10pt}
\end{table}

\subsection{Meta-learned Multilayer Perceptrons}~\label{sec:exp_mlp}
Our results so far have confirmed the Bayes-optimal mapping in the linear case and demonstrated that this mapping can be learned from data. We now show that the same approach can be applied in a non-linear setting, demonstrating that it is possible to learn a hypernetwork that identifies the optimal initial weights for multilayer perceptrons (MLPs).

Let $f_{\bm{\theta}}:\mathbb{R}^2 \rightarrow \mathbb{R}$ be a two-layer MLP with parameter vector $\bm{\theta} \in \mathbb{R}^P$. 
We represent each task distribution by a 2-vector $\bm{\mu}_{\rvw} \in \mathbb{R}^2$. 
For each task distribution $\bm{\mu}_{\rvw}$, we define a mean in parameter space via a fixed mapping $m:\mathbb{R}^2 \rightarrow \mathbb{R}^P$ so that  
$m(\mu_w) \in \mathbb{R}^P$.  
Task-level parameters $\rvw_i \in \mathbb{R}^P$ are then drawn from a Gaussian around that mean:  $\rvw_i \sim \mathcal{N}(m(\bm{\mu}_{\rvw}),\, \sigma_{\rvw}^2 \rmI).$
In our experiment we take $\bm{\mu}_{\rvw}$ to be uniformly distributed over $[-3,3]^2$.

For each task, the inputs $\rvx \in \mathbb{R}^2$ are i.i.d. standard Gaussian, $\rvx \sim \mathcal{N}(\bm{0}, \rmI)$ and the target outputs are produced by a MLP with the task’s weights, plus observation noise, $y = f_{\rvw_i}(\rvx) + \varepsilon$, $\varepsilon \sim \mathcal{N}(0, \sigma_y^2).$ We then generate a \emph{support set}: $\{(x_s, y_s)\}_{s=1}^{k_{\text{spt}}}$ and a \emph{query set}: $\{(x_q, y_q)\}_{q=1}^{k_{\text{qry}}}$ for that task.

\noindent{\bf Results.}
For all methods we evaluate after $K=3$ inner gradient updates on each task’s support set and report coefficient of determination ($R^2$) and normalized mean squared error (nMSE) on a held-out test prior using a larger evaluation set. The results are  in Table \ref{tab:nn_results}. Our hypernetwork approach achieves performance that is close to Oracle MAML, despite significantly less computational cost since it does not need to re-train for each prior. It also gets closer to the oracle results than Pooled MAML, showing that it appropriately adapts the solution it finds to the different priors.

\begin{table}[t]
\caption{Neural network case: performance on a held-out test prior after $K{=}3$ inner updates. Higher $R^2$ and lower nMSE are better.}
\begin{center}
\begin{tabular}{lcc}\toprule
\textbf{Method} & \textbf{R}$^2$ $(\uparrow)$ & \textbf{nMSE} $(\downarrow)$ \\
\midrule
Oracle MAML & 0.6801 & 0.3183 \\
\midrule
Pooled MAML & 0.6523 & 0.3460 \\
Meta-learned Hypernet (Ours) & \textbf{0.6662} & \textbf{0.3321} \\
\bottomrule
\end{tabular}
\end{center}
\label{tab:nn_results}
\vspace{-20pt}
\end{table}

\subsection{Rotated MNIST Digit Classification}~\label{sec:exp_rotmnist}
We now evaluate this hypernetwork approach on a standard vision dataset: digit classification on \emph{Rotated MNIST}. This is a modified version of the original MNIST dataset~\citep{lecun2010mnist} where task distributions are indexed by a rotation angle. This experiment is designed to (i) test our method on a nonlinear, high-dimensional classification problem, and (ii) explicitly quantify the computational advantage of amortized meta-learning relative to baselines that require per-prior outer-loop optimization.

\noindent{\bf Task Distribution and Data Generation.}
Each task corresponds to classifying MNIST digits under a rotation transformation. Let $\alpha \in [-90^\circ, 90^\circ]$ denote a rotation angle. Given an image $\rvx \in \mathbb{R}^{28\times 28}$ with label $y \in \{0,\dots,9\}$, we define the task-specific input as $\rvx_\alpha = \mathrm{Rotate}(\rvx;\alpha)$ (bilinear interpolation), while keeping the label unchanged. A task consists of a \emph{support set} $D^{\mathrm{spt}}=\{(\rvx_{\alpha,i},y_i)\}_{i=1}^{k_{\mathrm{spt}}}$ and a \emph{query set} $D^{\mathrm{qry}}=\{(\rvx_{\alpha,j},y_j)\}_{j=1}^{k_{\mathrm{qry}}}$ sampled from the MNIST image pool. In order to make this task more challenging, we let the rotation angle $\alpha$ for each task be drawn from a von Mises distribution centered at mean $\mu$ with concentration parameter $\kappa$ (we use $\kappa=8$ across all experiments). Throughout, we evaluate on a fixed set of prior mean angles $\mathcal{A}=\{-90,-60,-30,0,30,60,90\}$ degrees, and report performance averaged over $\mathcal{A}$.

\noindent{\bf Prior Representation.}
We represent each task distribution (angle) by the 2D unit vector $\mu(\alpha) = \big[\cos(\alpha),\,\sin(\alpha)\big]^\top,$ which serves as the input to the hypernetwork. During meta-training we sample a collection of angle-priors and split them into meta-train, meta-validation, and meta-test prior sets. Each task uses a single angle per task. 

\noindent{\bf Meta-learned Model.}
The base learner is an MLP classifier $f_{\bm{\theta}}:\mathbb{R}^{784}\rightarrow \mathbb{R}^{10}$ with two hidden layers (widths $256$ and $256$) and ReLU activations; $\bm{\theta}\in\mathbb{R}^P$ denotes all weights and biases. Given an initialization $\bm{\theta}_{\mathrm{init}}$, we perform $K=3$ gradient steps on the support loss (cross-entropy) to obtain adapted parameters $\theta'$, then evaluate query accuracy and cross-entropy. We use first-order MAML gradients (no higher-order derivatives) and enable the same training-time options (e.g., common random numbers) across methods for a controlled comparison.

\noindent{\bf Hyperparameter Selection.}
We select one configuration per method using a held-out meta-validation split, then re-run each selected configuration across multiple random seeds to report mean and standard deviation.  All reported results use $K=3$ inner updates, $\kappa=8$, and the same evaluation angles $\mathcal{A}$. Code to reproduce our results is included in the supplementary materials.

\noindent{\bf Results.} In addition to the Oracle MAML and Pooled MAML baselines, we also include results for a variant of Oracle MAML called \emph{Grid MAML Library} in which a library of initializations learned across a fixed angle grid. Then at evaluation time, the nearest grid angle is chosen and adapted from the stored initialization.  Table~\ref{tab:rotmnist_results} reports classification accuracy averaged over angles in $\mathcal{A}$, with mean and standard deviation across $S=5$ independent seeds. We also report mean cross-entropy for completeness. Our hypernetwork approach substantially outperforms Pooled MAML and is competitive with oracle-style baselines while avoiding per-prior re-training.

\begin{table*}[t]
\caption{Rotated MNIST digit classification results averaged over $\mathcal{A}=\{-90,-60,-30,0,30,60,90\}$. We report mean $\pm$ std over $S$ seeds of the \emph{angle-averaged} accuracy and cross-entropy after $K{=}3$ inner updates. Higher accuracy and lower cross-entropy are better. Time measured is training plus evaluation.}
\begin{center}
\begin{tabular}{lccc}
\toprule
\textbf{Method} & \textbf{Accuracy} $(\uparrow)$ & \textbf{Cross-Entropy} $(\downarrow)$ & \textbf{Time (mins)}\\
\midrule
Oracle MAML (per-prior re-trained) & $0.9550 \pm 0.0043$ & $0.1469 \pm 0.0136$ & $34.3 \pm 1.0$ \\
Grid MAML & $0.9510 \pm 0.0024$ & $0.1588 \pm 0.0072$ & $33.7 \pm 4.4$\\
\midrule
Pooled MAML (shared init) & $0.9377 \pm 0.0089$ & $0.2079 \pm 0.0275$ & $\mathbf{8.3 \pm 2.5}$\\
Meta-learned Hypernetwork (Ours)   & $\mathbf{0.9483 \pm 0.0074}$ & $\mathbf{0.1714 \pm 0.0264}$ & $10.5 \pm 2.9$ \\
\bottomrule
\end{tabular}
\end{center}
\label{tab:rotmnist_results}
\vspace{-10pt}
\end{table*}

\subsection{Mini-ImageNet Few-Shot Classification with Image Corruptions}
\label{sec:exp_miniimagenet_2d}

We next evaluate the hypernetwork approach on a more challenging few-shot vision benchmark: \emph{mini-ImageNet} classification~\citep{vinyals2016matching,ravi2017optimization} under distribution shift induced by image corruptions \citep{hendrycks2019benchmarkingneuralnetworkrobustness}. In this setting, task distributions are indexed by corruption-severity parameters. This experiment is designed to (i) test our method on a higher-dimensional, few-shot image classification problem, and (ii) measure whether our hypernetwork method remains effective when the underlying shifts are more realistic than simple geometric transformations. We consider a two-dimensional family of distributions: each prior is defined by a pair of corruption severity levels $(s_1, s_2)$, one for each of two corruption types applied sequentially to every image. This tests whether a hypernetwork conditioned on a 2D descriptor can simultaneously adapt to two independent sources of distribution shifts.

\noindent{\bf Task Distribution.}
We construct a family of task distributions over pairs of image corruptions: fog severity $s_1 \in \{1,3,5\}$ and elastic distortion severity $s_2 \in \{1,3,5\}$, yielding $|\mathcal{S}| = 9$ distinct priors. These corruptions were chosen because fog suppresses global contrast, causing images to collapse toward a uniform gray; elastic distortion warps local spatial structure, deforming object geometry. Given a clean image $\mathbf{x}$, the corrupted input is produced by applying both corruptions sequentially, $\mathbf{x}_{s_1,s_2} = \mathrm{ElasticDistort}\!\left(\mathrm{Fog}(\mathbf{x};\,s_1);\,s_2\right)$. Each task is a 5-way, 5-shot classification episode with 15 query examples per class.

\noindent{\bf Prior Representation.}
Each prior $(s_1, s_2)$ is embedded as a 2D vector
\begin{equation}
    \bm{\mu}(s_1, s_2) = \left[\,2\frac{s_1 - s_{\min}}{s_{\max} - s_{\min}} - 1,\;\;
                                2\frac{s_2 - s_{\min}}{s_{\max} - s_{\min}} - 1\,\right]^\top \in [-1,1]^2,
\end{equation}
with $s_{\min}{=}1$, $s_{\max}{=}5$, so that the nine priors map to the lattice $\{-1,0,+1\}^2$. This vector is the sole input to the hypernetwork $h_\phi$; no other side information is provided. The hypernetwork outputs the parameters of the final linear classification head, while the convolutional trunk parameters are shared and updated by the outer optimizer jointly.

\noindent{\bf Meta-learned Model.}
The base learner is a standard mini-ImageNet four-block convolutional classifier for $84{\times}84$ RGB inputs with 32 channels per block, each block consisting of $\mathrm{Conv}(3{\times}3) \to \mathrm{BatchNorm} \to \mathrm{ReLU} \to \mathrm{MaxPool}(2)$, followed by a 5-way linear head.

\paragraph{Inferring Prior Embeddings from Images.}
To test robustness to the assumption that $(s_1,s_2)$ are available at test time, we train a
second hypernetwork variant in which the prior embedding is inferred from the support images.
We first train a small convolutional severity predictor $f_\psi$ (four-block ConvNet, Huber loss
$\delta{=}0.5$) on $1{,}000$ labeled images per pair from the full $\{1,2,3,4,5\}^2$ grid,
achieving a mean absolute error of $0.47$ severity units on held-out data. A separate
hypernetwork is then trained end-to-end using $\hat{\mu}=\mathrm{mean}_{x\in X_s}f_\psi(x)$
as its prior embedding in place of the oracle $\mu(s_1,s_2)$, so no severity label is required
at training or test time beyond what supervises $f_\psi$ itself.

\begin{table}[t]
\caption{Mini-ImageNet 5-way few-shot accuracy ($K{=}1$ inner update) for 9 oracle MAML models
and our meta-learned hypernetwork across the $3{\times}3$ fog $\times$ elastic-distortion severity grid
$\{1,3,5\}^2$. Each oracle row is trained on the indicated condition
$(s_1^{\mathrm{tr}},s_2^{\mathrm{tr}})$ and evaluated on all nine test conditions;
\textbf{bold diagonal} entries mark each oracle's matched-condition accuracy.
The final row shows the single hypernetwork, which uses no per-prior retraining;
\textbf{bold} entries in that row indicate where it equals or exceeds the matched-condition oracle.
Results reported as mean\,$\pm$\,std over 5 seeds (oracle) and 3 seeds (hypernetwork).}
\begin{center}
\resizebox{\textwidth}{!}{%
\begin{tabular}{ccccccccccc}
\toprule
\multicolumn{2}{c}{\textbf{Trained on}} & \multicolumn{9}{c}{\textbf{Test condition} $(s_1, s_2)$} \\
$s_1^{\mathrm{tr}}$ & $s_2^{\mathrm{tr}}$
  & $(1,1)$ & $(1,3)$ & $(1,5)$ & $(3,1)$ & $(3,3)$ & $(3,5)$ & $(5,1)$ & $(5,3)$ & $(5,5)$ \\
\midrule
1 & 1
  & $\mathbf{.503}_{\pm.041}$ & $.468_{\pm.044}$ & $.443_{\pm.041}$ & $.467_{\pm.039}$ & $.434_{\pm.038}$ & $.412_{\pm.037}$ & $.427_{\pm.034}$ & $.399_{\pm.034}$ & $.378_{\pm.032}$ \\
1 & 3
  & $.490_{\pm.031}$ & $\mathbf{.480}_{\pm.028}$ & $.470_{\pm.025}$ & $.458_{\pm.029}$ & $.450_{\pm.025}$ & $.436_{\pm.028}$ & $.426_{\pm.024}$ & $.414_{\pm.021}$ & $.397_{\pm.018}$ \\
1 & 5
  & $.451_{\pm.033}$ & $.454_{\pm.029}$ & $\mathbf{.453}_{\pm.028}$ & $.418_{\pm.037}$ & $.426_{\pm.029}$ & $.424_{\pm.032}$ & $.391_{\pm.029}$ & $.395_{\pm.027}$ & $.391_{\pm.026}$ \\
3 & 1
  & $.498_{\pm.025}$ & $.469_{\pm.023}$ & $.445_{\pm.023}$ & $\mathbf{.489}_{\pm.027}$ & $.457_{\pm.023}$ & $.432_{\pm.023}$ & $.462_{\pm.022}$ & $.430_{\pm.019}$ & $.404_{\pm.016}$ \\
3 & 3
  & $.491_{\pm.038}$ & $.485_{\pm.037}$ & $.475_{\pm.033}$ & $.484_{\pm.036}$ & $\mathbf{.478}_{\pm.037}$ & $.465_{\pm.033}$ & $.464_{\pm.036}$ & $.454_{\pm.032}$ & $.436_{\pm.026}$ \\
3 & 5
  & $.470_{\pm.041}$ & $.471_{\pm.043}$ & $.470_{\pm.040}$ & $.460_{\pm.039}$ & $.463_{\pm.041}$ & $\mathbf{.461}_{\pm.043}$ & $.441_{\pm.035}$ & $.445_{\pm.038}$ & $.439_{\pm.037}$ \\
5 & 1
  & $.467_{\pm.037}$ & $.448_{\pm.034}$ & $.434_{\pm.032}$ & $.466_{\pm.033}$ & $.447_{\pm.033}$ & $.427_{\pm.027}$ & $\mathbf{.457}_{\pm.033}$ & $.435_{\pm.027}$ & $.414_{\pm.024}$ \\
5 & 3
  & $.477_{\pm.021}$ & $.468_{\pm.024}$ & $.462_{\pm.020}$ & $.472_{\pm.025}$ & $.467_{\pm.026}$ & $.459_{\pm.024}$ & $.465_{\pm.023}$ & $\mathbf{.459}_{\pm.019}$ & $.447_{\pm.018}$ \\
5 & 5
  & $.456_{\pm.033}$ & $.458_{\pm.031}$ & $.459_{\pm.033}$ & $.452_{\pm.029}$ & $.457_{\pm.030}$ & $.457_{\pm.033}$ & $.446_{\pm.028}$ & $.450_{\pm.029}$ & $\mathbf{.447}_{\pm.029}$ \\
\midrule
\multicolumn{2}{l}{\textbf{Hyper (Ours)}}
  & $\mathbf{.515}_{\pm.008}$ & $\mathbf{.506}_{\pm.007}$ & $\mathbf{.492}_{\pm.005}$ & $\mathbf{.499}_{\pm.015}$ & $\mathbf{.491}_{\pm.006}$ & $\mathbf{.483}_{\pm.006}$ & $\mathbf{.477}_{\pm.012}$ & $\mathbf{.467}_{\pm.005}$ & $\mathbf{.454}_{\pm.005}$ \\
\multicolumn{2}{l}{Hyper, inferred $\hat{\mu}$ (Ours)}
  & $.508_{\pm.006}$ & $.501_{\pm.004}$ & $.486_{\pm.004}$
  & $.497_{\pm.003}$ & $.491_{\pm.001}$ & $.471_{\pm.002}$
  & $.474_{\pm.002}$ & $.472_{\pm.004}$ & $.455_{\pm.005}$ \\
\bottomrule
\end{tabular}%
}
\end{center}
\label{tab:miniimagenet_2d_results}
\vspace{-10pt}
\end{table}

\noindent{\bf Results.}
Table~\ref{tab:miniimagenet_2d_results} reports mean\,$\pm$\,std accuracy for each of the nine oracle models evaluated across all nine test conditions, with the hypernetwork shown in the final row for comparison. Each oracle row corresponds to a model trained on a single condition $(s_1^{\mathrm{tr}},s_2^{\mathrm{tr}})$; the bolded diagonal entries are where training and test conditions match, giving each oracle its best-case advantage.

\noindent{\bf Discussion.}
Three patterns stand out. First, oracle models degrade substantially outside their training condition: the model trained on $(1,1)$ falls from $0.503$ on its matched condition to $0.378$ on the maximally shifted condition $(5,5)$, a drop of $0.125$ accuracy points. Second, the matched-condition oracle does not always win its own column: at several test conditions including $(1,5)$ and $(5,1)$, a model trained on a different prior achieves higher mean accuracy (e.g., at $(1,5)$ the $(3,3)$-oracle scores $0.475$ vs.\ the matched $(1,5)$-oracle's $0.453$; at $(5,1)$ the $(5,3)$-oracle scores $0.465$ vs.\ the matched oracle's $0.457$), suggesting that training exclusively on a single condition can limit feature diversity and produce a weaker specialist than expected. Third, the single hypernetwork surpasses the matched-condition oracle at all nine test conditions---with advantages ranging from $+0.007$ at $(5,5)$ to $+0.039$ at $(1,5)$ and a mean gain of $+0.017$---from a single training run conditioned on the 2D severity embedding. Notably, the hypernetwork also exhibits substantially lower seed-to-seed variance ($\sigma = 0.005$--$0.015$) compared to the oracle ($\sigma = 0.030$--$0.041$), indicating that exposure to all nine priors during training leads to a more stable optimization trajectory. Finally, the hypernetwork variant with image-inferred embeddings achieves a mean accuracy of $0.484$ across all nine conditions, only $0.003$ below the oracle-embedding variant, with no condition showing a statistically significant difference. This confirms that the performance advantage does not require access to severity labels at test time: a lightweight predictor that estimates the prior from support images is sufficient to recover nearly all the gain, at the cost of separate supervised training of $f_\psi$.

\section{Related Work}
The idea of predicting the weights of a neural network as a function of context has been used in a variety of settings \citep{ha2017hypernetworks,chauhan2024brief}. We focus here on its use in meta-learning, reinforcement learning, and physics-informed machine learning as these are all prime cases where the behavior of the network should change across episodes or environments.

The hierarchical Bayesian view of meta-learning  \citep{grant2018recasting} offers a different perspective, in which the goal is not simply to learn a single weight initialization but rather a distribution that assigns high probability to the optimal weights across different tasks. This can be viewed as learning a generative model for the learner's weights. In the spirit of variational autoencoders \citep{kingma2019introduction}, this suggests an amortized inference approach in which the approximate posterior over weights is predicted as a function of the labeled examples~\citep{gordon2019metalearning}. Interestingly, learning the conditional mean alone (i.e., ignoring the variance) can itself be viewed as a form of hypernetwork learning. \citet{qiao2018few}  develop an approach along these lines and apply it to few-shot classification. Hypernetworks have also been used to make meta-learning more efficient by reducing the dimensionality of the learning problem \citep{zhao2020meta}. More recently, similar methods have been used to learn a distribution over the parameters of LoRA adapters \citep{hu2022lora} to support fast LLM adaptation \citep{zhang2025amortized}. Unlike previous methods, which apply amortized inference inside the inner adaptation loop, ours uses hypernetworks at a higher level: from the task distribution parameters to the meta-level parameters directly. %

In reinforcement learning, zero-shot transfer is a key challenge to which hypernetworks have been applied \citep[HyperZero;][]{rezaei-shoshtari2023hypernetworks}. In HyperZero, policies are first independently learned for parameterized Markov Decision Processes across different parameter settings. Then a hypernetwork is learned to predict the weights of the policy network as a function of MDP parameters. In contrast to ours, this approach is not end-to-end but decouples the hypernetwork learning into two stages: learning many different policy networks and consolidation by learning a supervised hypernetwork.

Another related approach comes from the literature on physics-informed neural networks (PINNs). One primary application of PINNs is to solve differential equations using neural networks. Here it is often advantageous to be solve different problems with the same functional form where the parameters may change. To attack this setting, an approach called solution bundles \citep{flamant2020solving,flores2025improved} have been proposed, where the weights of the neural networks are learned as a function of the differential equation parameters. To our knowledge, ours is the first to unify these related approaches within the meta-learning paradigm while maintaining a focus on learning a mapping from task distributions to initial model weights. This approach improves adaptability to new task environments by removing the need to retrain the meta-learner from scratch.

\section{Limitations and Future Work}\label{sec:limitations_and_future_work}

Our hypernetwork-based meta-learning approach has two key limitations that may hinder its broader applicability. First, it requires that task vectors are available to serve as input to the hypernetwork. Such vectors may not be present for certain types of tasks. Second, the space of task distributions must be prespecified prior to meta-learning. Extrapolating beyond this space of distributions may lead to poor generalization from the hypernetwork since it has not adequately learned effective weight initializations for these tasks. An interesting direction of future work is to automate the discovery of meaningful task variation dimenions.

\section{Conclusion}

Creating strong artificial intelligence systems that are able to rapidly adapt their behavior to a wide range of settings requires instilling effective inductive biases in those systems. Meta-learning is a promising approach for doing so, creating systems that have initial weights that instantiate a specific prior distribution over tasks and can be easily adapted with additional learning. However, traditional meta-learning methods rely on explicitly performing learning on tasks drawn from each task distribution they need to adapt to -- a costly proposition. By directly learning the mapping between task distributions and initial weights, we can immediately construct artificial neural networks that correspond to particular prior distributions. Our results show that this approach is possible, characterize the optimal solution in the linear case, and demonstrate that it is viable in more complex models. We see this as an important first step towards being able to automate meta-learning to allow us to more efficiently create learners with specific inductive biases.

\subsubsection*{Broader Impact Statement}
This paper presents work whose goal is to improve flexibility of meta-learning algorithms. Increasing the power of machine learning methods has the potential for both positive and negative societal consequences, but we do not see this work as having greater risk than other fundamental research in this area. As noted above, care should be taken when the task distribution goes beyond the range used for training, as the hypernetwork output may not be reliable in this case.

\subsubsection*{Acknowledgments}

This work was supported by grant
N00014-23-1-2510 from the Office of Naval Research.

\bibliography{refs}
\bibliographystyle{tmlr}

\appendix

\section{Proof of Theorem~\ref{thm:optimalblr}}\label{sec:appendix_proofs}
In this section we provide proofs for all theoretical claims from the main paper.

\optimalblr*
\begin{proof}
We begin by simplifying $J(\rvm_0, \rmP_0)$ using the form of a multivariate Gaussian density.
\begin{align}
    J(\rvm_0, \rmP_0) &= -\log \mathcal{N}(\rmX \rvm_0 \mid \bm{\Phi} \bm{\mu}_\rvw, \rmX \rmP_0 \rmX^\top + \bm{\Phi} \bm{\Sigma}_\rvw \bm{\Phi}^\top + (\sigma_0^2 + \sigma^2) \rmI) \\
    &= \frac{1}{2} \rvr^\top \left( \rmX \rmP_0 \rmX^\top + \bm{\Phi} \bm{\Sigma}_\rvw \bm{\Phi}^\top + (\sigma_0^2 + \sigma^2) \rmI \right)^{-1} \rvr \nonumber \\
    &\qquad + \frac{1}{2} \log \left| \rmX \rmP_0 \rmX^\top + \bm{\Phi} \bm{\Sigma}_\rvw \bm{\Phi}^\top + (\sigma_0^2 + \sigma^2) \rmI \right| + \frac{n}{2} \log(2 \pi), \nonumber
\end{align}
where $\rvr = (\rmX \rvm_0 - \bm{\Phi} \bm{\mu}_\rvw)$.

\textbf{Solving for $\rvm_0^*$.} In order to find the optimal $\rvm_0$, we take the gradient with respect to $J(\rvm_0, \rmX)$ and set it to zero.
\begin{equation}
   \nabla_{\rvm_0} J = \rmX^\top \left(\rmX \rmP_0 \rmX^\top + \bm{\Phi} \bm{\Sigma}_\rvw \bm{\Phi}^\top + (\sigma_0^2 + \sigma^2) \rmI \right)^{-1} (\rmX \rvm_0 - \bm{\Phi} \bm{\mu}_\rvw) = 0.
\end{equation}
For this condition to hold in general, we need
\begin{align}
   \rmX \rvm_0 - \bm{\Phi} \bm{\mu}_\rvw &= 0 \Rightarrow \\
   \rvm_0^* &= (\rmX^\top \rmX)^{-1} \rmX^\top \bm{\Phi} \bm{\mu}_{\rvw}.
\end{align}

\textbf{Solving for $\rmP_0^*$.} For notational convenience, let $\bm{\tilde{\Sigma}} = \rmX \rmP_0 \rmX^\top + \bm{\Phi} \bm{\Sigma}_\rvw \bm{\Phi}^\top + (\sigma_0^2 + \sigma^2) \rmI$. Then $J(\rvm_0, \rmP_0)$ may be written concisely as:
\begin{equation}
    J(\rvm_0, \rmP_0) = -\log \mathcal{N}(\rmX \rvm_0 \mid \bm{\Phi} \bm{\mu}_\rvw, \bm{\tilde{\Sigma}}).
\end{equation}
The partial derivative with respect to $\bm{\tilde{\Sigma}}$ may be computed using known formulas~\citep[Eq. 396]{petersen2012matrix}:
\begin{equation}
    \frac{ \partial J}{\partial \bm{\tilde{\Sigma}}} = \frac{1}{2} \left[ \bm{\tilde{\Sigma}}^{-1} - \bm{\tilde{\Sigma}}^{-1} \rvr \rvr^\top \bm{\tilde{\Sigma}}^{-1} \right].
\end{equation}
Using the definition of $\bm{\tilde{\Sigma}}$, we can compute the partial derivative of $J$ with respect to $\rmP_0$ by using the matrix-valued chain rule:
\begin{equation}
    \frac{\partial J}{\partial \rmP_0} = \rmX^\top \frac{ \partial J}{\partial \bm{\tilde{\Sigma}}} \rmX = \frac{1}{2} \rmX^\top \left[ \bm{\tilde{\Sigma}}^{-1} - \bm{\tilde{\Sigma}}^{-1} \rvr \rvr^\top \bm{\tilde{\Sigma}}^{-1} \right]\rmX.
\end{equation}
Therefore, for the partial derivative to be zero in general, we need
\begin{equation}
    \bm{\tilde{\Sigma}}^{-1} = \bm{\tilde{\Sigma}}^{-1} \rvr \rvr^\top \bm{\tilde{\Sigma}}^{-1}.
\end{equation}
Left-multiplying by $\bm{\tilde{\Sigma}}$ implies that $\bm{\tilde{\Sigma}} = \rvr \rvr^\top$. Substituting into the definition of $\bm{\tilde{\Sigma}}$ and rearranging,
\begin{equation}
    \rmX \rmP_0 \rmX^\top = \rvr \rvr^\top - \left( \bm{\Phi} \bm{\Sigma}_\rvw \bm{\Phi}^\top + (\sigma_0^2 + \sigma^2) \rmI \right).
\end{equation}
Solving for $\rmP_0$, we find that
\begin{equation}
    \rmP_0^* = (\rmX^\top \rmX)^{-1} \rmX^\top \left[\rvr \rvr^\top - \left( \bm{\Phi} \bm{\Sigma}_\rvw \bm{\Phi}^\top + (\sigma_0^2 + \sigma^2) \rmI \right) \right] \rmX (\rmX^\top \rmX)^{-1}.
\end{equation}

\end{proof}

\section{Verification of Optimal Meta-learned Hyperparameters}~\label{sec:exp_verification}

In this section we empirically validate our analytical solution for the optimal mean hyperparameter $\rvm_0^*$ from~\Eqref{eq:blr_optimal_mean} in Theorem~\ref{thm:optimalblr}. We ran two experiments to verify that our analytically derived expression coincides with the empiricially derived minimizer of the negative log marginal likelihood. We ran two experiments in $d=2$ dimensions with $n=50$ samples each.  In both cases the input examples were drawn i.i.d. from a standard normal $\rvx_i \sim \mathcal{N}(\bm{0}, \rmI)$ and we fixed $\rvw = \bm{\mu}_\rvw = [2.0,\,-1.0]^\top$. We compared two sets of features: $\phi(\rvx) = \rvx$ and $\phi(\rvx) = \rmA \rvx$  for fixed $\rmA = \begin{bmatrix}0.5 & 1 \\ 1.5 & 1\end{bmatrix}$.

For each case we computed the closed-form expression $\rvm_0^* =  (\rmX^\top \rmX)^{-1} \rmX^\top \bm{\Phi} \bm{\mu}_\rvw$ and compared this to 50 steps of gradient descent initialized at $\rvm_0^{(0)} = [-2,\,-2]^\top$ with learning rate $\alpha = 0.01$:
\begin{equation}
\rvm_0^{(t)} \leftarrow \rvm_0^{(t-1)} - \alpha \nabla_{\rvm_0} J(\rvm_0^{(t)}) \text{ for } t = 1, 2, \ldots, 50.
\end{equation}

\begin{figure}[h!]
  \centering
  \begin{subfigure}{0.45\textwidth}
    \centering
    \includegraphics[width=\linewidth]{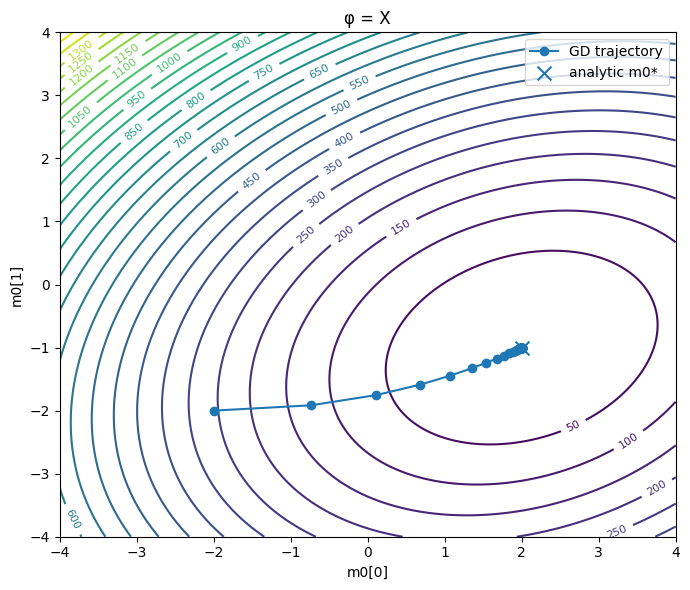}
    \caption{$\phi(\mathbf{x})=\mathbf{x}$}
  \end{subfigure}
  \begin{subfigure}{0.45\textwidth}
    \centering
    \includegraphics[width=\linewidth]{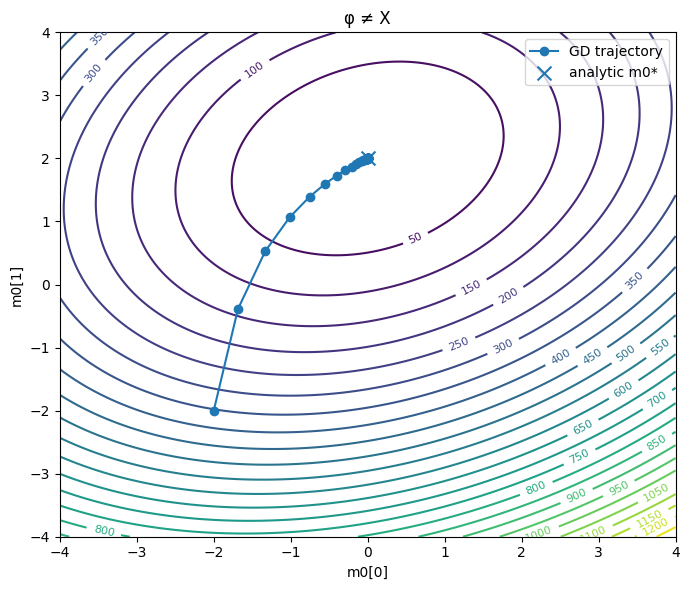}
    \caption{$\phi(\mathbf{x}) = \rmA \rvx$}
  \end{subfigure}
  \caption{Contour of \(J(\mathbf{m}_0)\) and gradient descent path for two choices of $\phi(\rvx)$. In both cases, the gradient descent trajectory converges to the analytic expression for $\rvm_0^*$.}
  \label{fig:m0_gradient_descent}
\end{figure}

Figure~\ref{fig:m0_gradient_descent} shows the contour plots of the loss  
$J(\rvm_0)=\tfrac12\|\rmX\rvm_0-\phi(\rmX)\,\rvw\|^2$,  
the gradient-descent trajectory, and the optimal analytic solution $\rvm_0^*$. These results demonstrate that our closed-form solution does indeed minimize $J(\rvm_0)$.

\section{Additional Experimental Details}\label{sec:appendix_experimental_details}
In this section we provide additional experimental details. All experiments were conducted on an internal cluster of NVIDIA A100 GPUs configured as multi-instance GPUs. Each compute job used a single instance with 10 GB of GPU memory.

\subsection{Hypernetwork training procedure}

The detailed training procedure for the hypernetworks used in Sections \ref{sec:exp_linear_gaussian} and \ref{sec:exp_mlp} is as follows:
\begin{itemize}
    \item \textbf{Input}: a sampled prior mean $\mu_w$
    \item \textbf{Output}: a predicted initialization $\theta_{\text{init}} \in \mathbb{R}^P$ for the learner 
    \item \textbf{Training}:
    \begin{enumerate}
        \item draw task weights $w_i \sim N(m(\mu_w), \sigma_w^2 I_P)$,
        \item sample support/query sets from $f_{w_i}$,
        \item perform one-step adaptation from $\theta_{\text{init}} = h_\phi(\mu_w)$ on the support set to obtain $\theta_i$,
        \item measure the loss on that task’s query set.
    \end{enumerate}
    We average those query losses into a scalar hyper-loss, and backpropagate \textbf{through the inner update} to update the hyper-network parameters $\phi$.
\end{itemize}

\subsection{Settings for linear experiment}
\label{sec:settings_linear}

The settings for the algorithms evaluated in Section \ref{sec:exp_linear_gaussian} were as follows:

\textbf{Common settings across all cases} \\
Noise: $\sigma_y = 0.1$ \\
Task weight variance: $\sigma_w = 1.0$ \\
Inner learning rate (adaptation): $\alpha = 0.01$ (one step) \\
Support/query sizes: $k_{\text{spt}} = 10$, $k_{\text{qry}} = 10$ \\
Evaluation tasks per prior: 50 \\
Patience: 10 validation intervals \\
Validation interval: every 50 steps \\[6pt]

\textbf{(1) Hyper-network $h_\phi(\mu) \to \theta_{\text{init}}$} \\
Initialization: predicted $\theta_{\text{init}}$ from a $2 \to 64 \to 64 \to P$ MLP (ReLU) \\
Outer optimizer: AdamW (weight decay $1 \times 10^{-4}$) \\
Hyper learning rate: $1.3 \times 10^{-2}$ \\
Hyper steps: 2000 \\
Batching: 4 priors per batch, 8 tasks per prior \\
Regularization: $8 \times 10^{-4} \cdot \|\theta_{\text{init}}\|^2$ \\
Objective: minimize average query loss after one inner update (with $3$ inner steps, per-parameter $\alpha$) \\

\textbf{(2) Pooled MAML (shared initialization across priors)} \\
Initialization: one shared $\theta_{\text{init}}$ across all training priors \\
Outer optimizer: Adam \\
Meta learning rate: $1 \times 10^{-2}$ \\
Outer steps: 1000 \\
Meta-batch size: 100 tasks per step, sampled from random priors \\
Objective: minimize query loss averaged over tasks from all priors \\[6pt]

\textbf{(3) Per-prior MAML} \\
Initialization: one $\theta_{\text{init}}$ retrained separately for each test prior \\
Outer optimizer: Adam \\
Meta learning rate: $1 \times 10^{-2}$ \\
Outer steps: 1000 \\
Meta-batch size: 100 tasks per step, sampled from that prior \\
Objective: minimize query loss tailored to the given test prior \\

\subsection{Settings for MLP experiment}
\label{sec:settings_mlp}

The settings for the algorithms evaluated in Section \ref{sec:exp_mlp} were as follows.

\textbf{Common settings across all cases} \\
Learner model: two-layer MLP ($2 \to 32 \to 1$, LeakyReLU activation with slope $0.1$) \\
Task weight variance: $\sigma_w = 0.3$ \\
Observation noise: $\sigma_y = 0.1$ \\
Inner adaptation: $K = 3$ steps with per-parameter step sizes 
$\alpha = \mathrm{softplus}(\rho)$, bounded in $[1 \times 10^{-5}, 5 \times 10^{-2}]$ \\
Support/query sizes (train): $k_{\text{spt}} = 10$, $k_{\text{qry}} = 20$ \\
Support/query sizes (eval): $k_{\text{spt}} = 20$, $k_{\text{qry}} = 200$ \\
Evaluation tasks: 16  \\
Task weight prior means: $m(\mu)$ given by frozen linear map $\mathbb{R}^2 \to \mathbb{R}^P$ \\
Optimizer: gradients clipped to norm $0.5$ \\
Validation interval: 10 steps; Patience: 15 intervals \\[6pt]

\textbf{(1) Hyper-network $h_\phi(\mu) \to \theta_{\text{init}}$} \\
Architecture: $2 \to 64 \to 64 \to P$ MLP (ReLU) \\
Outer optimizer: AdamW (weight decay $1 \times 10^{-4}$) \\
Hyper learning rate: $1.3 \times 10^{-2}$ \\
Hyper steps: 2000 \\
Batching: 4 priors per batch, 8 tasks per prior \\
Regularization: $8 \times 10^{-4} \cdot \|\theta_{\text{init}}\|^2$ \\
Objective: minimize query loss after adaptation with shared per-parameter step sizes \\[6pt]

\textbf{(2) Pooled MAML (shared initialization across priors)} \\
Initialization: one shared $\theta_{\text{init}}$ across all training priors \\
Outer optimizer: Adam \\
Meta learning rate: $1 \times 10^{-2}$ \\
Meta steps: 400 \\
Meta-batch size: 32 tasks per step, sampled across random priors \\
Objective: minimize query loss averaged over all priors \\[6pt]

\textbf{(3) Per-prior MAML oracle} \\
Initialization: one $\theta_{\text{init}}$ retrained separately for each test prior \\
Outer optimizer: Adam \\
Meta learning rate: $1 \times 10^{-2}$ \\
Meta steps: 400 \\
Meta-batch size: 32 tasks per step, sampled from that prior \\
Objective: minimize query loss specific to the test prior (oracle baseline) \\

\subsection{Experimental Details for Rotated MNIST experiment}
\label{sec:appendix_details_rotated_mnist}

We compare four approaches, all evaluated using the same adaptation procedure and the same fixed evaluation angles $\mathcal{A}$.
\begin{itemize}
    \item \emph{Oracle MAML (per-prior re-trained).} For each test-time angle prior $\mu(\alpha)$, run an outer-loop meta-optimization to learn a dedicated initialization $\theta_0(\alpha)$ (and step-size parameters, when applicable). This is an oracle upper bound but is computationally expensive because it scales with the number of priors evaluated.
    \item \emph{Grid MAML library.} Train a library of initializations on a grid of angles, then at evaluation time choose the nearest grid angle and adapt from that stored initialization.
    \item \emph{Pooled MAML.} Learn a single shared initialization $\theta_0$ across all priors, with no conditioning on $\mu(\alpha)$.
    \item \emph{Meta-learned hypernetwork (ours).} Train a hypernetwork $h_\phi:\mathbb{R}^2\rightarrow\mathbb{R}^P$ that predicts $\theta_{\mathrm{init}}=h_\phi(\mu(\alpha))$ (and associated learned step-size parameters) directly from the prior descriptor.
\end{itemize}

\begin{figure*}[ht]
    \centering
    \includegraphics[width=\linewidth]{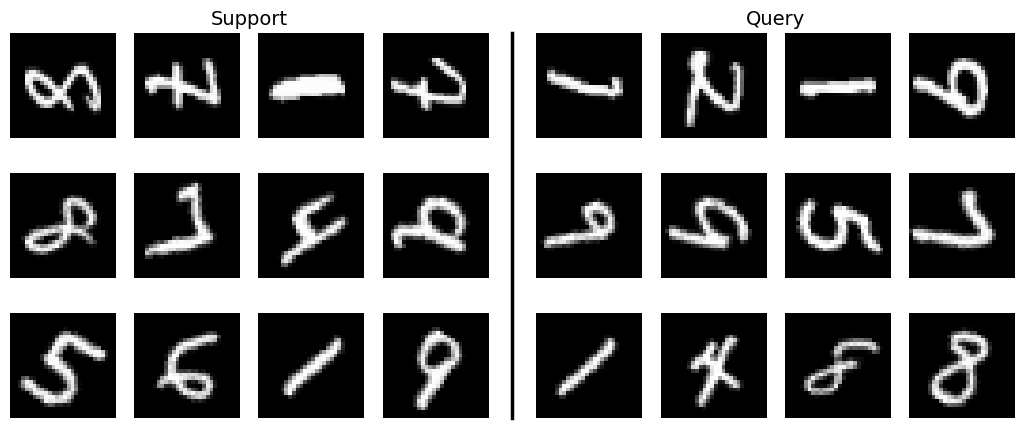}
    \caption{Sample tasks from Rotated MNIST with each row belonging to a different task. For each task, a rotation angle $\alpha$ is sampled from a von Mises distribution centered at a given mean angle.}
    \label{fig:rot_mnist_viz}
\end{figure*}

Tasks from this setting are visualized in Figure~\ref{fig:rot_mnist_viz}.

\subsection{Experimental Details for mini-Imagenet Few-shot Classification with Image Corruptions}
\label{sec:appendix_details_miniimagenet_2d}

During meta-training, episode severities are drawn stochastically from a discrete Gaussian around the prior mean ($\sigma_{\mathrm{train}}=0.40$); at evaluation they are fixed to the prior mean. The hypernetwork generates all parameters of the linear head (weights and biases, $4005$ parameters total) using the Weight-HyperInit scheme \citep{beck2022hypernetworksmetareinforcementlearning}, which initialises the final layer of $h_\phi$ so that the generated head has the same per-element variance as a Kaiming-uniform initialization at the start of training. Adaptation uses first-order MAML with $K{=}1$ inner gradient step.
 
Each oracle model trains on exactly one $(s_1,s_2)$ condition: 20{,}000 outer steps with 8 tasks per step (160K training task-adaptations), validating on its own condition only (40K validation task-adaptations over 400 checkpoint intervals), plus a final evaluation across all 9 test conditions (5.4K tasks). Each oracle job runs in approximately 20 GPU-hours; the nine oracle jobs are fully parallelizable, requiring 180 total GPU-hours with $\sim$20 hours of wall-clock time. The hypernetwork trains with 8 priors $\times$ 4 tasks per step (640K training task-adaptations) and validates on all 9 priors at each checkpoint (360K validation task-adaptations), completing in approximately 101 GPU-hours on a single GPU.

\section{Computational Cost and Scalability}\label{sec:appendix_computational_cost}
Because all methods share the same inner-loop adaptation (same $K$, same $k_{\mathrm{spt}}$), their \emph{test-time} per-task adaptation cost is comparable; the key difference is whether the method requires \emph{per-prior outer-loop optimization}.
Let $C_{\mathrm{fb}}$ denote the cost of one forward-backward pass through the base MLP on a single example (scaling on the order of $P$ for dense layers). For a single task adaptation with $K$ steps and support size $k_{\mathrm{spt}}$, the dominant cost is $C_{\mathrm{adapt}} = O(K\,k_{\mathrm{spt}}\,C_{\mathrm{fb}})$.
At evaluation, each method additionally performs query forward passes of cost $O(k_{\mathrm{qry}}\,C_{\mathrm{f}})$; this is shared across methods and does not change the qualitative comparison. The \emph{training-time} (or test-time re-training) costs differ sharply:
\begin{itemize}
    \item \emph{Oracle MAML:} requires an outer-loop training run \emph{per evaluated prior} (here, per angle in $\mathcal{A}$), so the cost scales as $O(|\mathcal{A}|\,T_{\mathrm{maml}})$ where $T_{\mathrm{maml}}$ is the cost of one full MAML meta-training run.
    \item \emph{Grid MAML Library:} similarly scales with the number of grid angles $|\mathcal{G}|$ used to populate the library, i.e., $O(|\mathcal{G}|\,T_{\mathrm{maml}})$, plus negligible storage and nearest-neighbor lookup.
    \item \emph{Pooled MAML:} incurs $T_{\mathrm{maml}}$ once (shared across priors), but cannot condition on $\mu(\alpha)$.
    \item \emph{Hypernetwork (ours):} incurs a single meta-training run $T_{\mathrm{hyp}}$ to learn $h_\phi$, after which conditioning on a new prior requires only a forward pass through the hypernetwork, $O(C_{\mathrm{hyp}})$, to produce $\theta_{\mathrm{init}}$, followed by the same adaptation cost $C_{\mathrm{adapt}}$. In practice $C_{\mathrm{hyp}}$ is small compared to repeated outer-loop optimization and is paid once per prior.
\end{itemize}
When many priors must be evaluated (or when priors shift over time), the amortized hypernetwork provides a large computational advantage: oracle-style approaches scale linearly with the number of priors, while our method scales essentially as one-time training plus inexpensive per-prior inference.

\end{document}

%% file: math_commands.tex
\usepackage{amsmath,amsfonts,bm}

\def\eqref#1{equation~\ref{#1}}
\def\Eqref#1{Equation~\ref{#1}}

\def\1{\bm{1}}

\def\rvm{{\mathbf{m}}}

\def\rvr{{\mathbf{r}}}

\def\rvw{{\mathbf{w}}}
\def\rvx{{\mathbf{x}}}
\def\rvy{{\mathbf{y}}}

\def\rmA{{\mathbf{A}}}

\def\rmI{{\mathbf{I}}}

\def\rmP{{\mathbf{P}}}

\def\rmX{{\mathbf{X}}}

\DeclareMathAlphabet{\mathsfit}{\encodingdefault}{\sfdefault}{m}{sl}
\SetMathAlphabet{\mathsfit}{bold}{\encodingdefault}{\sfdefault}{bx}{n}